\documentclass[final,3p,times,twocolumn]{elsarticle}
\usepackage[T1]{fontenc}
\usepackage{amsmath,amssymb,mathtools}
\usepackage{graphicx,booktabs,tabularx,array,multirow}
\usepackage{algorithm,algpseudocode}
\usepackage{microtype,siunitx,url}
\usepackage{placeins,flafter,cuted,capt-of}
\usepackage{xcolor}
\usepackage[hidelinks]{hyperref}
\hypersetup{pdfauthor={Md Monir Ahammod Bin Atique, Mohsin Hossain, Abu Omayer}, pdfsubject={Bangla handwritten character recognition}}
\graphicspath{{figures/}}
\begin{document}
\begin{frontmatter}
\title{Multimodal Semantic Fusion Architecture for Bangla Handwritten Character and Digit Recognition: Dataset Benchmarking and Additional OCR Evaluations}
\author[he]{Md Monir Ahammod Bin Atique\corref{cor}}\ead{atique.cse@uttarauniversity.edu.bd}
\author[he]{Mohsin Hossain}\ead{mohsin.hossain@uttarauniversity.edu.bd}
\author[he]{Abu Omayer}\ead{omayer@uttarauniversity.edu.bd}
\address[he]{Department of Computer Science and Engineering, Uttara University, Dhaka 1230, Bangladesh}
\cortext[cor]{Corresponding author: Md Monir Ahammod Bin Atique.}
\begin{abstract}
The similarity of letter forms, incomplete strokes and considerable variations in handwriting among young students still make it difficult to recognize isolated Bangla characters and digits. We explore this problem on a 60-class dataset of 24,420 handwritten images from primary schools in Bangladesh, and evaluate nine image-based architectures along with a Multimodal Semantic Fusion Network (MSFN). The visual branch uses VGG16 features, while the semantic branch creates class representations with multilingual BERT. We describe the feature projection and two fusion formulations considered in the study. In the primary-school dataset, a custom deep convolutional neural network achieved a test accuracy of 94.26\%. In the MSFN experiment, the test accuracy achieved was 99.61\%. We further analyze four Bangla OCR evaluations with 60, 46, 50 and 49 classes and report the test accuracies as 94.92\%, 97.44\%, 98.25\% and 100.00\% respectively. Class-wise results, agreement measures and experimental figures demonstrate important differences between datasets not captured by accuracy alone. The results allow for detailed benchmark reporting and motivate controlled experiments for visual--semantic fusion and generalization to unseen writers.
\end{abstract}
\end{frontmatter}

\section{Introduction}
Handwritten character recognition (HCR) is a basic part of optical character recognition (OCR) and it is the task of transforming handwritten symbols into machine readable labels \cite{9151144}. Recent surveys document progress and challenges in HCR \cite{alkendi2024advancements,alhamad2024handwritten}. In practice, this type of technology has been used for automated assessment of handwritten coursework and institutional records \cite{shaju2024document}, clinical documentation \cite{tabassum2022online,maiti2024improved}, archival processing \cite{jansen2025developing}, document and invoice digitization \cite{patel2024case}, and portable handwriting interfaces \cite{weng2020new}. Studies in handwriting dynamics and writer attributes reveal variability in input data \cite{hasan2024dynamics,palaiahnakote2024robust}. Data augmentation and robust classification have also been investigated to tackle recognition problems \cite{de2024data,chen2025fine}. Related recognition problems include postal sorting \cite{prommas2024cnn}, license-plate reading \cite{du2012automatic}, and recognition of numbers in financial documents \cite{11106794}. We have focused this study on isolated Bangla letters and numerals, rather than full-line transcription.

\begin{figure}[!t]
\centering\includegraphics[width=.95\columnwidth]{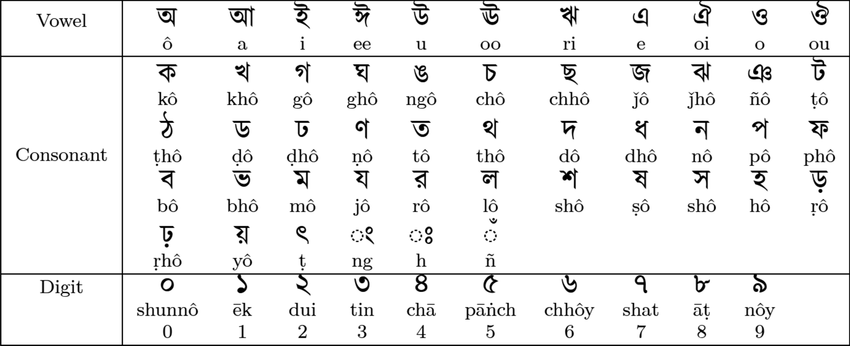}
\caption{Basic Bangla vowels, consonants, and digits \cite{opu2024handwritten}.}
\label{fig:alphabet}
\end{figure}

Bangla is used widely in Bangladesh and the surrounding regions \cite{548747,mahi2025bangladial}. It has an elementary character set of 11 vowels, 39 consonants and ten digits \cite{handique2024review,RABBY2018528}. This inventory is extended by vowel signs and compound characters \cite{singh2018comprehensive,gupta2025text}, while unique penmanship conventions add further variability \cite{pal2012handwriting}. Differences between symbols can be a short stroke or a terminal curve. Variability within a class increases when writers have little practice. Such difficulties are acute in handwriting collected from primary school learners. Figure~\ref{fig:alphabet} shows the basic alphabet and numeral categories studied herein.

Convolutional networks learn stroke-sensitive representations directly from images \cite{alom2017handwritten}, while traditional HCR systems use shape descriptors and discriminative classifiers \cite{shamim2018handwritten,shrivastava2019handwritten}. Recent Bangla HCR studies have been concentrated on compact CNNs \cite{opu2024handwritten,songram2024ras}, classifier ensembles \cite{haque2025sondhinet,uddin2025ongkonet} and attention-based networks \cite{tapu2025bangla}. An important open question for our setting is how such architectures deal with irregular forms produced by early-stage writers, as opposed to neatly written digit-only benchmarks.

To answer this question, we use the BanglaPrimarySchool (BPS) dataset and a visual--semantic feature framework. We test nine image-based networks on the same 60-class task. The proposed Multimodal Semantic Fusion Network (MSFN) aligns pretrained VGG16 image features with multilingual BERT (mBERT) class representations. Feature construction, scoring options and optimization are described in the methods section. We also consider results on four other Bangla OCR datasets with different inventories of classes. Their scores are reported separately, to avoid giving the impression that nonidentical recognition tasks are directly comparable.

The contributions are a controlled set of visual baseline comparisons for primary-school handwriting, a specification of the visual and semantic feature pathways and associated algorithms, and a fuller empirical analysis that considers aggregate scores, learning curves, agreement measures, and difficult classes. The key point is reliable recognition of isolated characters under substantial handwriting variability, not that any single accuracy figure solves the larger Bangla OCR problem.

\section{Literature review}
\subsection{Bangla handwriting datasets and early recognition methods}
The development of Bangla HCR is very much dependent on the datasets on which the systems are evaluated. CMATERdb contains unconstrained Bangla material \cite{sarkar2012cmaterdb1}; BanglaLekha-Isolated contains a large set of isolated handwritten symbols \cite{biswas2017banglalekha}; Ekush contains a multipurpose set of Bangla character forms \cite{rabby2018ekush}; and NumtaDB contains numeral examples from multiple sources \cite{alam2018numtadb}. These datasets allow for reproducible comparison, but the tasks are not interchangeable. Sets using only numerals, sets using only basic letters and sets using compound characters differ in label inventory, image source and difficulty. Hence a score on one cannot be taken to rank against a score on another without a common evaluation protocol.

Previous recognition systems were based on handcrafted visual features, multilayer perceptrons, support vector machines or ensembles \cite{shamim2018handwritten,shrivastava2019handwritten}. In their CMATERdb evaluation, Alom et al. \cite{alom2017handwritten} studied deep belief networks and convolutional models for handwritten Bangla digits, and reported 98.78\% on CMATERdb. Other CNN alternatives were BornoNet \cite{RABBY2018528}, an Inception-based character recognizer \cite{adnan2018handwritten} and a digit-oriented deep CNN evaluated on a large dataset \cite{shawon2018bangla}. ShonkhaNet proposed a capsule-based approach on Bangla digits \cite{haque2018shonkhanet}. The continued interest in handcrafted features, convolution and capsule routing testifies to a pragmatic trade-off: small stroke details must be preserved even as overall glyph appearance changes.

These benchmark collections also show the reasons why evaluation has to be reported at class level. A digit classifier usually has a ten-way recognition problem as in NumtaDB \cite{alam2018numtadb}. BanglaLekha and Ekush have many more character forms \cite{biswas2017banglalekha,rabby2018ekush}. An average accuracy obtained on digits cannot be compared to a 60-class accuracy without considering the change in the possible confusions. Writing instruments, crop boundaries, backgrounds, image normalization and writer recruitment may affect the learned decision boundaries even among character datasets. We therefore keep the class inventory and sample counts in the evaluation tables for our primary school collection, and explore the confusion structure rather than reporting a single final score. This emphasis is also consistent with surveys of offline Indic handwriting recognition \cite{pal2012handwriting,singh2018comprehensive}. A recent review of Bangla OCR also points to dataset coverage and irregular letterforms as still unresolved issues \cite{gupta2025text}.

\subsection{Deep learning and ensemble methods for Bangla HCR}
Character classification has been heavily inspired by architectures for general recognition of images. Residual connections improve optimization of deep models \cite{he2016deep}; densely connected layers encourage feature reuse \cite{huang2017densely}; Inception modules incorporate multiple spatial scales \cite{szegedy2016rethinking}; and MobileNetV2 emphasizes efficient inverted residual blocks \cite{sandler2018mobilenetv2}. VGG16 is still a useful feature extractor, as its convolutional stages create a simple, well-studied hierarchy \cite{simonyan2014very}. But the usefulness of pre-trained networks on small handwriting images depends on the data distribution and the subsequent task-specific training, not only on their performance on photographic image classification.

Opu et al. \cite{opu2024handwritten} have evaluated a compact CNN on CMATERdb, BanglaLekha-Isolated, ISI, Ekush and a merged collection. They describe a roughly 13~MB model and report 96.87\% recognition accuracy. This work highlights the computational cost of character recognition, especially for mobile or classroom deployment. Amin et al. \cite{amin2023fine} investigated handcrafted-feature classifiers and fine-tuned stacked CNNs for Bangla digits, reporting 97.43\% on PUST DB and 96.14\% on a Kaggle dataset. Mahmud et al. \cite{al2024bangla} compared CNN, ResNet50 and DenseNet121 variants for digits. Their reported DenseNet121 results reached 99.09\% on Ekush and 97.65\% on their custom collection. These numbers show the potential of CNN feature hierarchies for their respective tasks, but the datasets and class definitions are different to those used in BPS.

Islam et al. \cite{islam2022ratnet} proposed RATNet that combines residual, convolutional, and attention mechanisms for Bangla character recognition. Their evaluations include IUBMCdb, IUBCCdb, ISI and CMATERdb with a reported 99.66\% on a numeral task. The method shows that residual and attention components can be combined without requiring a pure transformer-based classifier. Das et al. \cite{das2025deep} designed a hybrid CNN--BiLSTM--multiclass SVM for the 12,000-image BHAN-2024 collection and reached 97.08\% accuracy. Sequence-aware layers may utilize the order of spatial features, but isolated-character inputs do not offer the complete temporal structure available in online handwriting.

Another approach is to combine predictions or features from multiple convolutional systems. Haque et al. \cite{haque2025sondhinet} proposed SondhiNet, which combines CNN features with tree and SVM classifiers. Their evaluations report results around 97--98\% on Ekush, BanglaLekha and CMATERdb. In their digit-focused D3Net study, Haque et al. \cite{haque2025d} employed three lightweight CNNs and achieved 99.52\% on NumtaDB. Uddin et al. \cite{uddin2025ongkonet} reported accuracy over 99\% on NumtaDB with ResNet50, MobileNet and a custom CNN in OngkoNet, and further tested additional collections of digits. Ikbal et al. \cite{ikbal2025intelligent} explored InceptionV3, ResNet50, DenseNet121 and an ensemble for digits. They presented 99.86\% for InceptionV3 and 99.97\% for the ensemble in their evaluation. These results provide evidence for ensemble learning as a practical design choice, while also showing why high numeral-only accuracies should not be assumed for all Bengali letters.

In our experiments, ensemble studies are especially relevant to the ResNet50V2--MobileNetV2 comparator, but their aggregation approaches are not the same. Some systems average or vote over final classifier decisions, while others combine intermediate feature vectors before classification. These strategies have different parameter, memory and inference costs and their performance is dependent on the error diversity between component models. Our comparison therefore keeps the feature-fusion baseline alongside individual DenseNet121, MobileNetV2, InceptionV3, and ResNet152V2 models rather than considering all multi-network systems as a single method. The variants CNN--BiGRU and CNN--Transformer widen the comparison to sequence processing and attention after convolutional encoding. This design is inspired by the hybrid networks and residual--attention models studied in Bangla HCR \cite{islam2022ratnet,das2025deep}. However, note that each mechanism should be evaluated on the same data partition to isolate its practical contribution.

\subsection{Lightweight and attention-based recognition methods}
A particularly difficult extension of the classification of isolated basic letters is the recognition of compound characters. Songram et al. \cite{songram2024ras} proposed RAS-bengaliNet, a lightweight and explainable CNN for handwritten compounds. Their study used a dataset of more than 8,000 examples in 119 classes and evaluated public collections. High accuracies were reported together with Grad-CAM visualizations. The greater variety of classes and structures makes compound character recognition a different problem to BPS's 60 basic classes. Raquib et al. \cite{raquib2024vashanet} have investigated a deep convolutional system for Bangla basic characters. This is another task-specific baseline in this area.

To meet the requirements of resource-constrained applications, Hussain et al. \cite{hussain2025bnborno} proposed BnBorno-MNet, a MobileNetV2-based handwritten Bangla classifier. In their study they report 96.12\% on BanglaLekha-Isolated and also test Ekush and CBD2023. The motivation is directly relevant to classroom or portable systems where memory, inference time, and out-of-distribution robustness matter in addition to accuracy. Compact CNNs in \cite{opu2024handwritten,hussain2025bnborno} also suggest that smaller deployed models could be preferable if the recognition stage needs to run repeatedly on modest hardware. In these settings, training efficiency is not a sufficient measure of cost: model loading, per-image inference, and storage of learned weights become relevant. Our baseline tables therefore include training duration, load time, testing time and model size as well as accuracy. We are not trying to argue that there is an optimal architecture for all devices, but rather to uncover the accuracy--cost trade-offs for the BPS task. Chauhan et al. \cite{chauhan2024hcr} studied a broader script-independent classifier. Similar generalization issues are highlighted in related work on handwriting recognition across scripts \cite{singh2024inclusive,handique2024review}. Experiments on digit handwriting affected by motor difficulties also show the importance of preprocessing and writer variability: Muthureka et al. \cite{muthureka2025noise} reported an improvement from 93.54\% to 98.86\% using a noise-removal step with a personalized CNN in their distinct dataset. This is not a benchmark for Bangla but it supports studying irregular handwriting rather than assuming uniform penmanship.

Transformers have a different inductive bias. A vision transformer typically generates a sequence of image patches and learns relationships via self-attention \cite{dosovitskiy2020image} instead of using a conventional CNN. Tapu et al. \cite{tapu2025bangla} used a vision transformer for Bangla handwritten-character recognition and achieved 95.27\% in their experimental setup. This result puts our own vision-transformer baseline in an important context: a stronger or weaker performance of transformers across studies may be due to dataset size, pre-training, image resolution, augmentation, and tuning, rather than an intrinsic superiority of one family of architectures. Similar challenges with dataset-specific evaluation have been reported for Bangla and Indic OCR methods \cite{gupta2025text,alkendi2024advancements}.

\subsection{Research gap and scope}
Writer variation and limited training data are still persistent challenges in handwriting recognition \cite{singh2024inclusive,alkendi2024advancements}. Domain shift further complicates evaluation across different handwriting collections \cite{alhamad2024handwritten}. Augmentation and optimization strategies help but do not remove the need for representative samples and carefully separated evaluation subsets \cite{de2024data,reyad2023modified}. Also, studies based on air handwriting or other input modalities, e.g., \cite{saha2022real}, cannot be directly compared with scanned isolated characters. These distinctions are informed by work on generic recognition pipelines and differing feature resolutions \cite{srikantan1994handprinted}.

The above studies establish strong image-based baselines, especially for well-defined digit datasets. Our experiment, in contrast, focuses on 60 basic characters and digits written by young students and evaluates whether semantic class representations can be a complement to visual descriptors in that context. Thus the comparisons in the paper are organized around the common BPS evaluation on nine visual architectures, with separate reports on four additional OCR datasets. We see architecture, class inventory, data preparation and evaluation split as joint determinants of a reported recognition score, rather than treating accuracy in isolation as evidence of general superiority.

Table~\ref{tab:relatedstudies} provides a summary of representative Bangla HCR studies with the recognition tasks, architectures and reported outcomes. These results are taken from the respective publications and not re-evaluated on BPS. A direct numerical ranking is not possible due to differences in class inventories and evaluation splits.

\begin{strip}
\begin{minipage}{\textwidth}
\centering\footnotesize\setlength{\tabcolsep}{4pt}
\captionof{table}{Summary of related studies on Bangla handwritten character recognition.}
\label{tab:relatedstudies}
\begin{tabular}{p{.17\textwidth}p{.34\textwidth}p{.39\textwidth}}
\toprule
Study & Recognition setting and approach & Reported outcome or distinctive focus\\\midrule
Alom et al. \cite{alom2017handwritten} & CMATERdb digits; deep belief/CNN variants & 98.78\% on the cited digit evaluation\\
Amin et al. \cite{amin2023fine} & PUST DB and Kaggle digits; stacked CNN & 97.43\% and 96.14\%, respectively\\
Islam et al. \cite{islam2022ratnet} & Multiple Bangla datasets; residual--attention network & 99.66\% on the cited numeral setting\\
Opu et al. \cite{opu2024handwritten} & Multiple character benchmarks; compact CNN & 96.87\%; approximately 13~MB model\\
Mahmud et al. \cite{al2024bangla} & Ekush and custom digits; DenseNet121 & Up to 99.09\% and 97.65\%, respectively\\
Songram et al. \cite{songram2024ras} & 119 compound classes; explainable lightweight CNN & More than 8,000 samples; Grad-CAM interpretation\\
Das et al. \cite{das2025deep} & BHAN-2024; CNN--BiLSTM--SVM & 97.08\% on their 12,000-image collection\\
Haque et al. \cite{haque2025sondhinet} & Bangla character datasets; CNN and classifier voting & Approximately 97--98\% in the cited evaluations\\
Haque et al. \cite{haque2025d} & NumtaDB digits; three-CNN ensemble & 99.52\% on the reported test split\\
Uddin et al. \cite{uddin2025ongkonet} & Digits; ResNet/MobileNet/CNN ensemble & Above 99\% on the cited NumtaDB evaluation\\
Hussain et al. \cite{hussain2025bnborno} & BanglaLekha; mobile-focused MobileNetV2 & 96.12\% on the cited BanglaLekha setting\\
Ikbal et al. \cite{ikbal2025intelligent} & Digits; InceptionV3 and model ensemble & 99.86\% (InceptionV3), 99.97\% (ensemble)\\
Tapu et al. \cite{tapu2025bangla} & Bangla characters; vision transformer & 95.27\% in the cited evaluation\\\bottomrule
\end{tabular}
\end{minipage}
\end{strip}

\section{Methods and Materials}
\begin{figure*}[!t]
\centering\includegraphics[width=.98\textwidth]{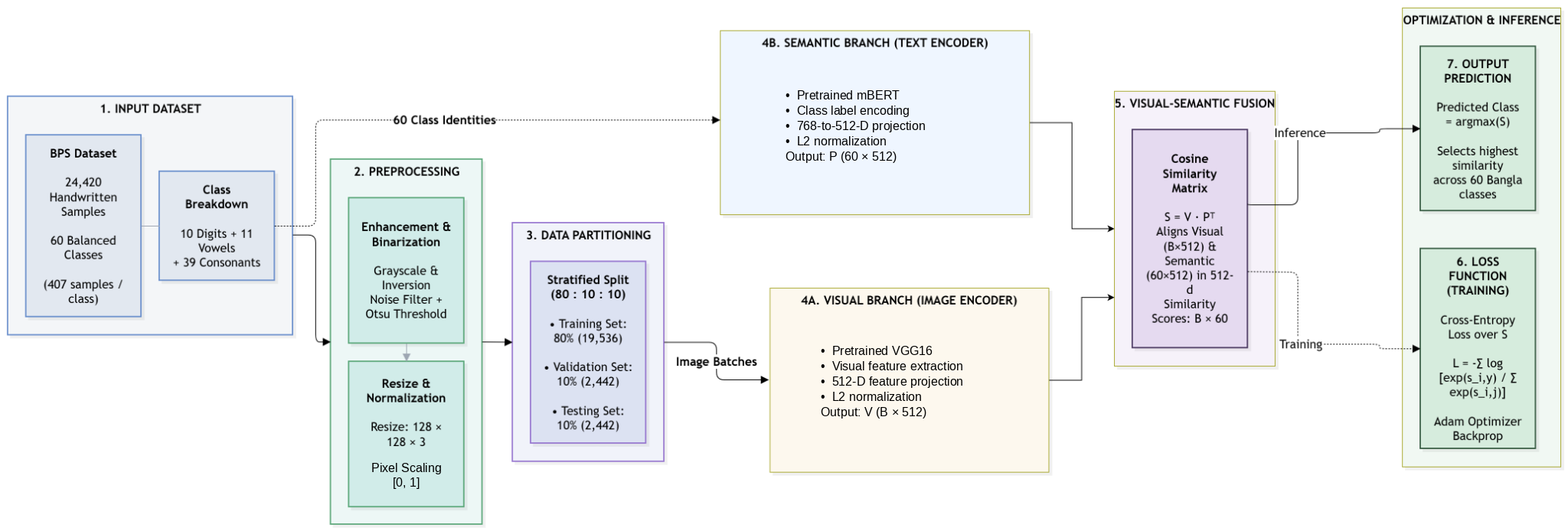}
\caption{Workflow of the proposed multimodal semantic fusion framework.}
\label{fig:sourceworkflow}
\end{figure*}

The proposed framework uses the combination of visual and semantic representations for Bangla character and digit recognition. Preprocessing, data partitioning, VGG16 and mBERT encoding, and shared-space prototype scoring are summarized in Fig.~\ref{fig:sourceworkflow}. Feature concatenation is discussed separately. We evaluate nine visual baselines on BPS, and conduct additional experiments on four OCR datasets.

\subsection{BPS dataset and data acquisition}
The BPS collection contains 24,420 cropped images of Bangla digits and basic letters. The 60 classes have 407 examples each: ten numeral classes (4,070 images), eleven vowel classes (4,477 images), and 39 consonant classes (15,873 images). The handwriting was collected from primary-school students in over 100 schools in Bangladesh. Students used ballpoint pens to write the assigned symbols in pre-defined boxes on printed collection forms. Filled forms were scanned and the writing regions were extracted, and the extracted samples were inspected for problems with segmentation or labeling. The class distribution and number of samples are shown in Table~\ref{tab:bps}.

\begin{table}[!t]
\centering\footnotesize
\caption{Class distribution of the BPS dataset.}
\label{tab:bps}
\begin{tabular}{lrrr}\toprule
Category & Classes & Images/class & Total images\\\midrule
Digits & 10 & 407 & 4,070\\
Vowels & 11 & 407 & 4,477\\
Consonants & 39 & 407 & 15,873\\\midrule
All symbols & 60 & 407 & 24,420\\\bottomrule
\end{tabular}
\end{table}

\subsection{Image preprocessing and data partitioning}
The preparation pipeline converts the cropped images to grayscale and uses polarity inversion to represent the handwriting foreground consistently. Noise reduction and Otsu thresholding are followed by resizing to $128\times128$ pixels for model input. The pixel intensities are normalized to $[0,1]$ as
\begin{equation}
I_{\mathrm{norm}}(u,v)=\frac{I_{\mathrm{processed}}(u,v)}{255}.
\label{eq:norm}
\end{equation}
The evaluation protocol uses stratified sampling to divide images into training (80\%), validation (10\%) and test (10\%) sets. Validation provides a model-selection signal, and the held-out test set is used for final performance reporting. The augmentation settings used for the baseline and multimodal experiments include shifts, shear, zoom, and image rotation. Transformed examples are part of the training pipeline. Algorithm~\ref{alg:preprocess} summarizes preprocessing, stratified partitioning and training-time augmentation.

\begin{algorithm}[!htbp]
\caption{Image preprocessing and stratified data partitioning}
\label{alg:preprocess}
\footnotesize
\begin{algorithmic}[1]
\Require Cropped images $\mathcal D=\{(I_i,y_i)\}$; class indices $1,\ldots,60$
\Ensure Training, validation, and test collections
\State Partition the images by class into 80/10/10 subsets
\For{each image $I_i$ in each subset}
 \State Convert to grayscale and invert foreground polarity
 \State Apply noise reduction and thresholding
 \State Resize to $128\times128$; normalize by Eq.~\eqref{eq:norm}
 \State Format channels for the selected network input
\EndFor
\State Apply geometric augmentation during training
\State \Return the three partitioned collections
\end{algorithmic}
\end{algorithm}

\subsection{Visual feature extraction using VGG16}\label{sec:visual}
\begin{figure*}[!t]
\centering
\includegraphics[width=\textwidth]{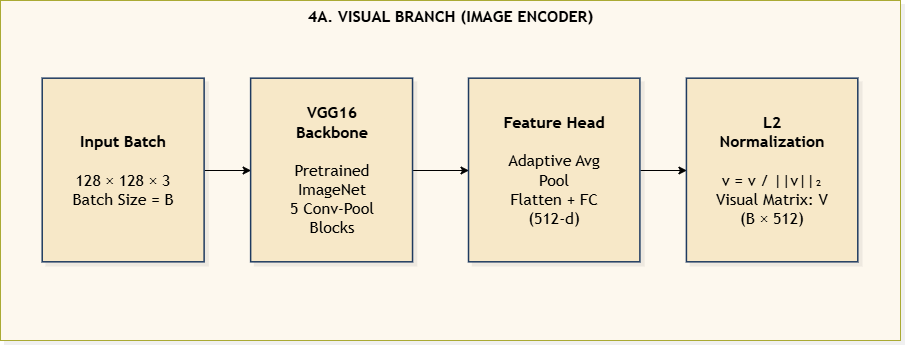}
\caption{Architecture of the visual encoding branch.}
\label{fig:visualbranch}
\medskip
\includegraphics[width=\textwidth]{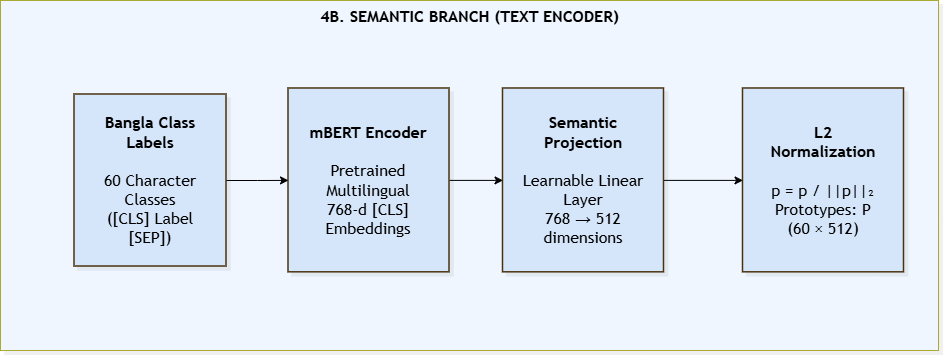}
\caption{Architecture of the semantic encoding branch.}
\label{fig:semanticbranch}
\end{figure*}

The visual pathway in MSFN uses a VGG16 backbone, initialized with ImageNet weights \cite{simonyan2014very}. The backbone consists of 13 convolutional layers and 5 max-pooling layers. In the feature-concatenation configuration, the pretrained convolutional base is frozen and its output is flattened. A dense layer with 512 ReLU units yields a visual feature vector. The prototype configuration, however, describes adaptive pooling and an embedding projection into a common 512-dimensional space. Both descriptions use the same basic hierarchy of learned image features, but differ in the resulting readout heads. The prototype-based visual pathway is visualized in Fig.~\ref{fig:visualbranch}. The input image batch is fed into the VGG16 backbone, followed by adaptive average pooling, a fully connected projection and $L_2$ normalization.

For the prototype formulation, we denote the pooled visual features of the $i$th sample by $f_v(I_i)$ and define
\begin{equation}
\mathbf v_i=\frac{W_vf_v(I_i)+\mathbf b_v}
 {\max(\epsilon,\|W_v f_v(I_i)+\mathbf b_v\|_2)},\quad \mathbf v_i\in\mathbb R^{512}.
\label{eq:visual}
\end{equation}
Normalizing the projected representation allows for a subsequent cosine-similarity comparison without dependence on vector magnitude. For a batch of $B$ images, we obtain the matrix $V\in\mathbb R^{B\times512}$.

\subsection{Semantic representation using multilingual BERT}\label{sec:semantic}
The semantic pathway uses a pretrained multilingual BERT encoder to build a class-based embedding dictionary. The textual input describes the corresponding Bangla character or digit. The prototype formulation uses a pooled representation of 768 dimensions for each class. The concatenation formulation represents up to 52 text tokens, each with 768 features, which are flattened for the concatenation branch. The difference is preserved in the description since the two encodings have different dimensions. The prototype pathway, as shown in Fig.~\ref{fig:semanticbranch}, encodes the whole class-label inventory with mBERT, extracts 768-dimensional class representations and projects them into the same 512-dimensional space as the visual embeddings.

In the prototype-matching branch, the embeddings for $C=60$ classes form a matrix $E\in\mathbb R^{60\times768}$. Each embedding is projected into the visual space by a learned projection:
\begin{equation}
\mathbf p_c=\frac{W_s\mathbf e_c+\mathbf b_s}
{\max(\epsilon,\|W_s\mathbf e_c+\mathbf b_s\|_2)},\quad
P=[\mathbf p_1^\top;\ldots;\mathbf p_C^\top].
\label{eq:semantic}
\end{equation}
Semantic features can be computed in advance of the image training with the text encoder frozen, thus avoiding repeated language-model inference for each handwritten crop. The class prototypes are the candidates for recognition and not the observations from the unknown input image. Algorithm~\ref{alg:features} summarizes the operations of the encoding branches shown in Figs.~\ref{fig:visualbranch} and~\ref{fig:semanticbranch}.

\begin{algorithm}[!htbp]
\caption{Visual feature extraction and semantic prototype construction}
\label{alg:features}
\footnotesize
\begin{algorithmic}[1]
\Require Image batch $B$; VGG16 encoder; mBERT embedding dictionary
\Ensure Normalized visual vectors $V$ and class prototypes $P$
\For{each image $I_i\in B$}
 \State Obtain convolutional feature map $f_v(I_i)$
 \State Pool and project features; $\mathbf v_i\gets\mathrm{norm}_2(W_vf_v(I_i)+\mathbf b_v)$
\EndFor
\For{each candidate class $c=1,\ldots,C$}
 \State Retrieve mBERT embedding $\mathbf e_c\in\mathbb R^{768}$
 \State $\mathbf p_c\gets\mathrm{norm}_2(W_s\mathbf e_c+\mathbf b_s)$
\EndFor
\State \Return $V=[\mathbf v_i]$ and $P=[\mathbf p_c]$
\end{algorithmic}
\end{algorithm}

\subsection{Feature fusion and classification}
The shared-space formulation defines the similarity between image $i$ and candidate class $c$ as
\begin{equation}
s_{ic}=\frac{\mathbf v_i^\top\mathbf p_c}
{\|\mathbf v_i\|_2\|\mathbf p_c\|_2},\qquad
\widehat y_i=\arg\max_{c\in\{1,\ldots,C\}}s_{ic}.
\label{eq:cosine}
\end{equation}
We can apply a softmax on the class scores to obtain a probability distribution that we can train with categorical cross-entropy. Given a mini-batch with target indices $y_i$, the objective is
\begin{equation}
\mathcal L_{\mathrm{CE}}=-\frac{1}{N}\sum_{i=1}^N\log
\frac{\exp(s_{i,y_i})}{\sum_{c=1}^{C}\exp(s_{ic})}.
\label{eq:loss}
\end{equation}
The method computes similarity to all candidate class prototypes for each input image. The correct class index is needed to compute the training loss, not to select the candidate presented to the classifier at prediction time. The inference procedure is formalized in Algorithm~\ref{alg:predict}, which scores all candidate prototypes and selects the class with the highest cosine similarity.

\begin{algorithm}[!htbp]
\caption{Cosine-similarity-based character classification}
\label{alg:predict}
\footnotesize
\begin{algorithmic}[1]
\Require Input images $X$, prototype bank $P=\{\mathbf p_c\}_{c=1}^{C}$
\Ensure Predicted class IDs $\widehat Y$ and similarity scores $S$
\For{each image $I_i\in X$}
 \State Obtain normalized visual representation $\mathbf v_i$
 \For{each candidate class $c=1,\ldots,C$}
  \State $S_{ic}\gets\operatorname{cos}(\mathbf v_i,\mathbf p_c)$
 \EndFor
 \State $\widehat y_i\gets\arg\max_c S_{ic}$
\EndFor
\State \Return $\widehat Y,S$
\end{algorithmic}
\end{algorithm}

The experimental design describes a separate \emph{feature-concatenation} architecture. It has two inputs, the image and a semantic embedding corresponding to a specific class label. The VGG16 representation and semantic vector are concatenated and passed through Dense(512, ReLU), Dropout(0.5) and Dense(60, Softmax). In that formulation, where $\oplus$ denotes vector concatenation, the classifier is written as
\begin{equation}
\widehat{\mathbf q}=\mathrm{Softmax}\bigl(W_o\,\mathrm{Drop}_{0.5}(
\mathrm{ReLU}(W_f[\mathbf v\oplus\mathbf e]+\mathbf b_f)) +\mathbf b_o\bigr).
\label{eq:concat}
\end{equation}
The concatenation formulation differs from the all-class decision rule in Eq.~\eqref{eq:cosine}. Prototype scoring compares each image with all candidate classes. Feature concatenation requires a specified semantic input for each image. The shared-space fusion and prediction steps are shown in Fig.~\ref{fig:sourceworkflow}, and the related encoder operations are illustrated in Figs.~\ref{fig:visualbranch} and~\ref{fig:semanticbranch}.

\subsection{Model training and checkpoint selection}
We train the network with Adam and categorical cross-entropy, monitoring validation and checkpointing the best weights. The batch size of 32, maximum of 100 epochs and initial learning rate of $10^{-3}$ for the visual/semantic experiment are defined in the experimental configuration table. The other sections specify the reduction of the learning rate by a factor of 0.2 after 3 unimproved epochs, early stopping after 8 epochs without improvement, and a minimum learning rate of $8\times10^{-7}$. Baseline-specific learning rates are listed separately in Table~\ref{tab:baselinesetup}. Experiments were implemented using TensorFlow 2.8/Keras, Hugging Face Transformers for mBERT and OpenCV for preprocessing. The computing environment included an Intel Core i7-11700K system with 16 GB RAM and a Kaggle P100 GPU accelerator. Algorithm~\ref{alg:train} provides an overview of the mini-batch optimization, validation monitoring, checkpoint selection and final test evaluation.

\begin{algorithm}[!htbp]
\caption{Model training and validation-based checkpoint selection}
\label{alg:train}
\footnotesize
\begin{algorithmic}[1]
\Require Training $D_t$, validation $D_v$, epochs $E$, batch size $32$
\Ensure Selected model parameters $\Theta^*$
\State Initialize pretrained visual encoder and semantic projection
\State Configure Adam, cross-entropy, learning-rate callback, checkpoint
\State Set best validation accuracy $a^*\gets-\infty$
\For{$e=1$ to $E$}
 \For{each training mini-batch $(X,Y)$}
  \State Extract features and build class scores
  \State Compute $\mathcal L_{\mathrm{CE}}$; backpropagate and update weights
 \EndFor
 \State Measure classification accuracy on $D_v$
 \If{$a_v>a^*$}
  \State Save weights $\Theta^*$; set $a^*\gets a_v$
 \EndIf
 \State Apply learning-rate schedule and stopping criterion
\EndFor
\State Restore $\Theta^*$; evaluate on the designated test set
\end{algorithmic}
\end{algorithm}

\section{Baseline models and evaluation metrics}
\subsection{Visual baseline architectures}
The experiment compares the multimodal method with nine other methods. Four use pretrained visual backbones: DenseNet121, MobileNetV2, InceptionV3 and modified ResNet152V2. DenseNet121 uses global average pooling and a fully connected layer with 256 units and dropout 0.5. MobileNetV2 is trained in two steps: first a frozen backbone with a new prediction head, and then fine-tuning the last 30 layers with a reduced learning rate. InceptionV3 and ResNet152V2 use their architecture-specific input scaling, global pooling and dense task heads of 512 and 1,024 units, respectively.

The ResNet50V2--MobileNetV2 ensemble concatenates pooled visual features from two backbones before the prediction head, instead of averaging two sets of final probabilities. The CNN--BiGRU hybrid uses convolutional layers to extract features, followed by a bidirectional recurrent layer with 128 units; the CNN--Transformer hybrid processes convolutional features with a four-head attention encoder. The vision transformer builds patch sequences for attention-based classification. The custom DCNN applies progressively deeper convolutions with 32, 64, 128 and 256 channels, with normalization and dropout. Table~\ref{tab:baselinesetup} gives the training performance, runtime, final learning rates, and reported parameter-storage estimates. These estimates are distinct from the serialized model sizes in Table~\ref{tab:baselinetest}. Note that the rankings should be interpreted considering differences in training and model capacity.

\begin{table*}[!t]
\centering\scriptsize\setlength{\tabcolsep}{3.6pt}
\caption{Training performance and computational characteristics of the BPS visual baselines.}
\label{tab:baselinesetup}
\begin{tabular}{lrrrrrrr}
\toprule
Architecture & Train time (s) & Train acc. & Train loss & Val. acc. & Val. loss & Final LR & Params (reported)\\\midrule
DenseNet121 & 1094.1 & 0.7812 & 0.8073 & 0.7996 & 0.7251 & $10^{-4}$ & 28.97 MB\\
MobileNetV2 & 1481.0 & 0.6875 & 0.7325 & 0.9001 & 0.3256 & $10^{-5}$ & 9.92 MB\\
InceptionV3 & 667.4 & 0.7500 & 0.7771 & 0.6944 & 1.0248 & $10^{-4}$ & 95.53 MB\\
ResNet50V2 + MobileNetV2 & 828.5 & 0.9062 & 0.3090 & 0.8554 & 0.4911 & $10^{-4}$ & 118.36 MB\\
Vision transformer & 713.2 & 0.5938 & 1.2863 & 0.4473 & 1.7821 & $10^{-4}$ & 4.81 MB\\
CNN + Transformer & 691.9 & 0.7812 & 0.8998 & 0.7163 & 0.8443 & $2\times10^{-5}$ & 650.98 KB\\
ResNet152V2 & 835.4 & 0.7812 & 0.4622 & 0.7696 & 0.7709 & $10^{-4}$ & 230.76 MB\\
CNN + BiGRU & 639.2 & 0.8438 & 0.5386 & 0.8987 & 0.3298 & $10^{-4}$ & 9.74 MB\\
Custom DCNN & 775.1 & 0.8125 & 0.4180 & 0.9369 & 0.2203 & $8\times10^{-7}$ & 6.41 MB\\\bottomrule
\end{tabular}
\end{table*}

\subsection{Evaluation metrics}
Test evaluation uses accuracy, precision, recall, macro F1, confusion matrices and Cohen's kappa. For class $c$, with the usual true-positive, false-positive and false-negative counts, the main measures are
\begin{align}
P_c&=\frac{TP_c}{TP_c+FP_c},\quad R_c=\frac{TP_c}{TP_c+FN_c},\\
F_{1,c}&=\frac{2P_cR_c}{P_c+R_c},\quad
F_{1,\mathrm{macro}}=\frac{1}{C}\sum_{c=1}^C F_{1,c}.
\label{eq:metrics}
\end{align}
Overall accuracy is the number of correct predictions divided by the evaluation support. The additional OCR reports contain Matthews correlation coefficients (MCC), kappa, cross-entropy log loss and some measures of the area under the ROC curve. Macro averages weight each class equally, so they are less likely than overall accuracy to hide class-level failures.

\section{Experimental results}
\subsection{Performance on the BPS dataset}
\begin{figure}[!htbp]
\centering\includegraphics[width=.94\columnwidth]{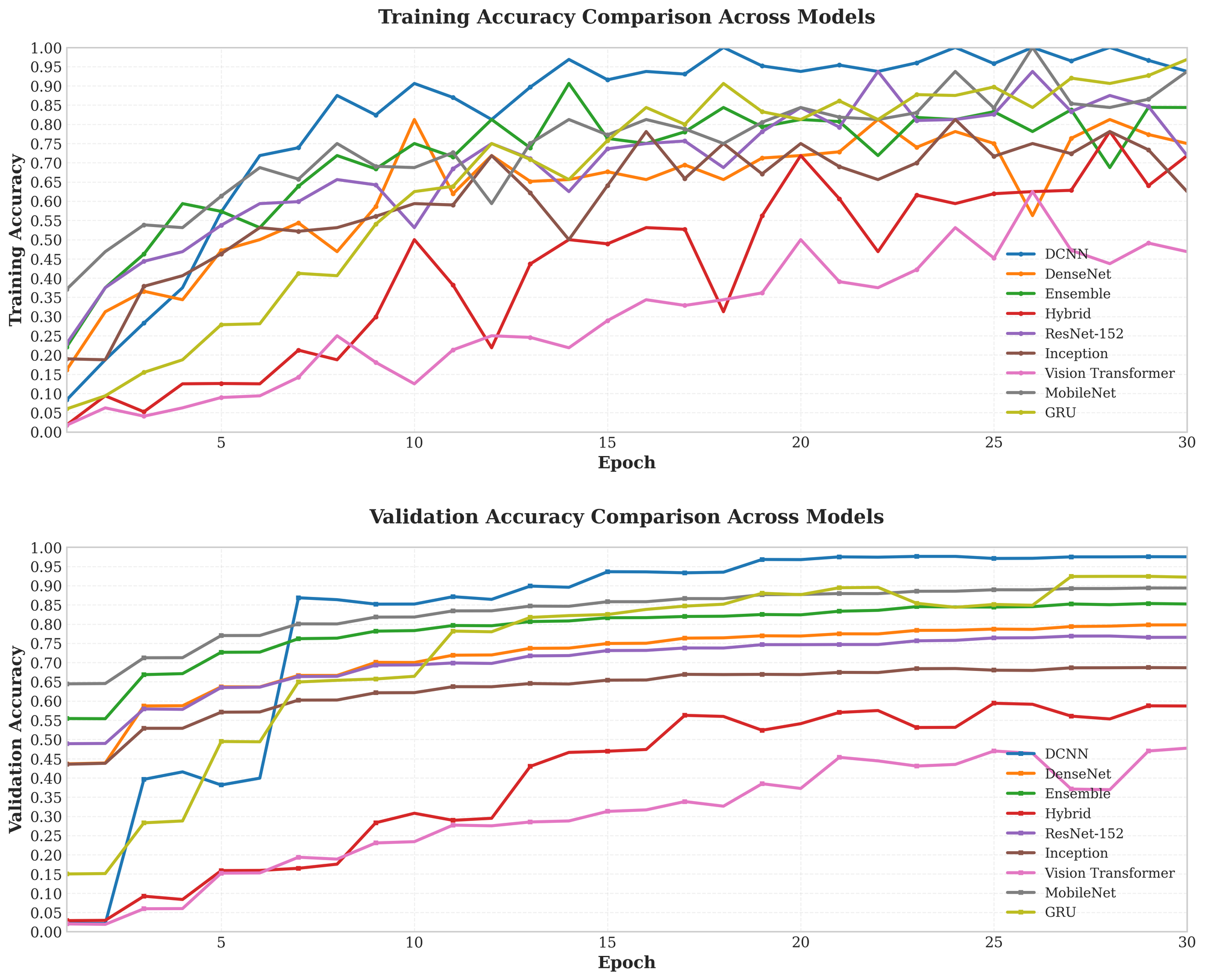}
\caption{Training and validation accuracy curves of the BPS visual baselines.}
\label{fig:baselinecurves}
\end{figure}

Table~\ref{tab:baselinetest} shows a comparison of the test metrics of the nine visual baselines with MSFN. The custom DCNN achieves the highest accuracy (94.26\%) and F1 (0.9424) using only visual information. CNN--BiGRU is the next strongest in test accuracy (90.83\%), followed by MobileNetV2 (90.14\%). In the reported settings, DenseNet121 achieves 80.21\% and the vision transformer 48.83\%. Differences in training settings and model capacity mean that these comparisons refer to the particular runs, not to a universal hierarchy of architectures. Their learning curves are shown in Fig.~\ref{fig:baselinecurves}. Cohen's kappa, load and testing times, and serialized model size were not available for MSFN. These entries are marked with dashes.

\begin{table*}[!t]
\centering\footnotesize\setlength{\tabcolsep}{5pt}
\caption{Comparative test performance of visual baselines and MSFN on the BPS dataset.}
\label{tab:baselinetest}
\begin{tabular}{lrrrrrrrr}
\toprule
Model & Accuracy & Precision & Recall & F1 & Kappa & Load (s) & Test (s) & Size (MB)\\\midrule
DenseNet121 & 0.8021 & 0.8044 & 0.8021 & 0.8004 & 0.7988 & 1.7324 & 30.4150 & 30.23\\
MobileNetV2 & 0.9014 & 0.9021 & 0.9014 & 0.9013 & 0.8997 & 0.7679 & 14.0425 & 10.44\\
InceptionV3 & 0.6947 & 0.6985 & 0.6947 & 0.6928 & 0.6896 & 1.8669 & 16.3349 & 88.23\\
ResNet50V2 + MobileNetV2 & 0.8552 & 0.8583 & 0.8552 & 0.8550 & 0.8527 & 1.6232 & 22.7691 & 106.18\\
Vision transformer & 0.4883 & 0.4985 & 0.4883 & 0.4756 & 0.4796 & 0.0068 & 16.3477 & 5.04\\
CNN + Transformer & 0.7157 & 0.7501 & 0.7157 & 0.7103 & 0.7109 & 0.0683 & 8.2513 & 2.00\\
ResNet152V2 & 0.7706 & 0.7756 & 0.7706 & 0.7699 & 0.7667 & 2.4913 & 26.4624 & 232.00\\
CNN + BiGRU & 0.9083 & 0.9133 & 0.9083 & 0.9084 & 0.9067 & 0.1262 & 6.9701 & 9.79\\
Custom DCNN & 0.9426 & 0.9472 & 0.9426 & 0.9424 & 0.9417 & 0.2050 & 8.8694 & 6.55\\
\textbf{MSFN} & \textbf{0.9961} & 0.9963 & 0.9961 & 0.9961 & --- & --- & --- & ---\\\bottomrule
\end{tabular}
\end{table*}

\begin{figure}[!htbp]
\centering\includegraphics[width=.98\columnwidth]{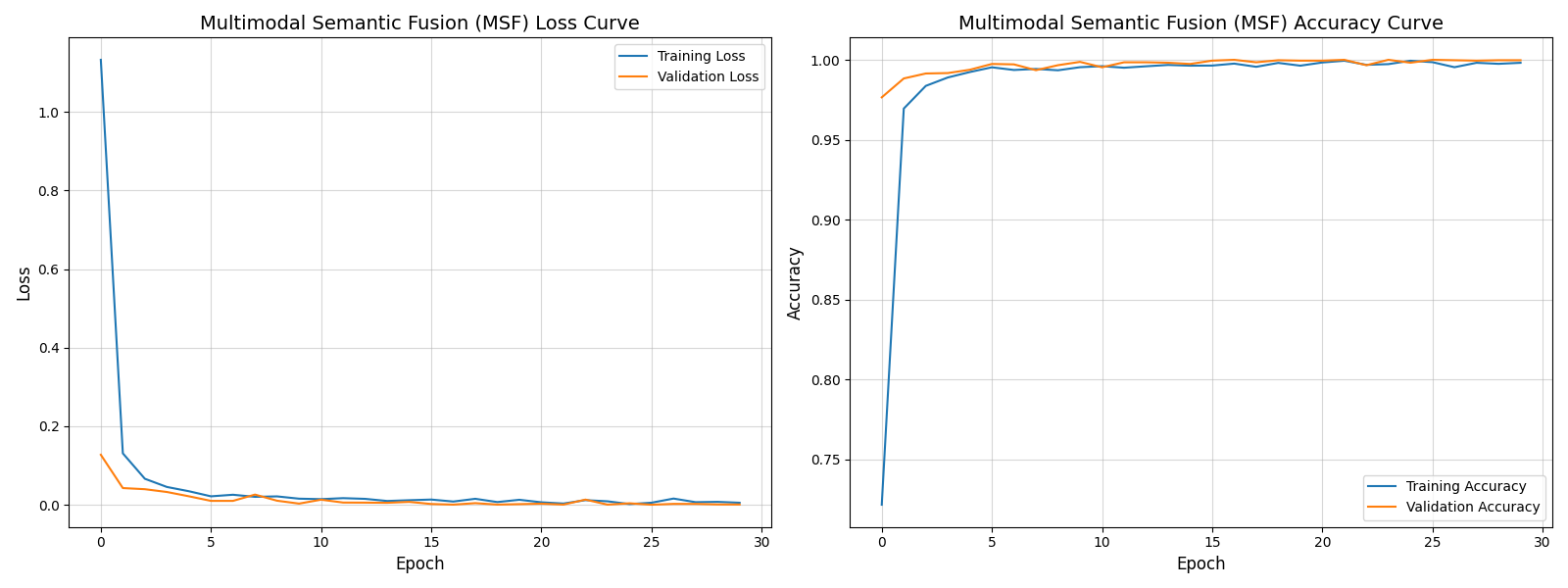}
\caption{Training and validation accuracy and loss curves of MSFN on BPS.}
\label{fig:bpsplots}
\end{figure}

\begin{figure}[!htbp]
\centering\includegraphics[width=.89\columnwidth]{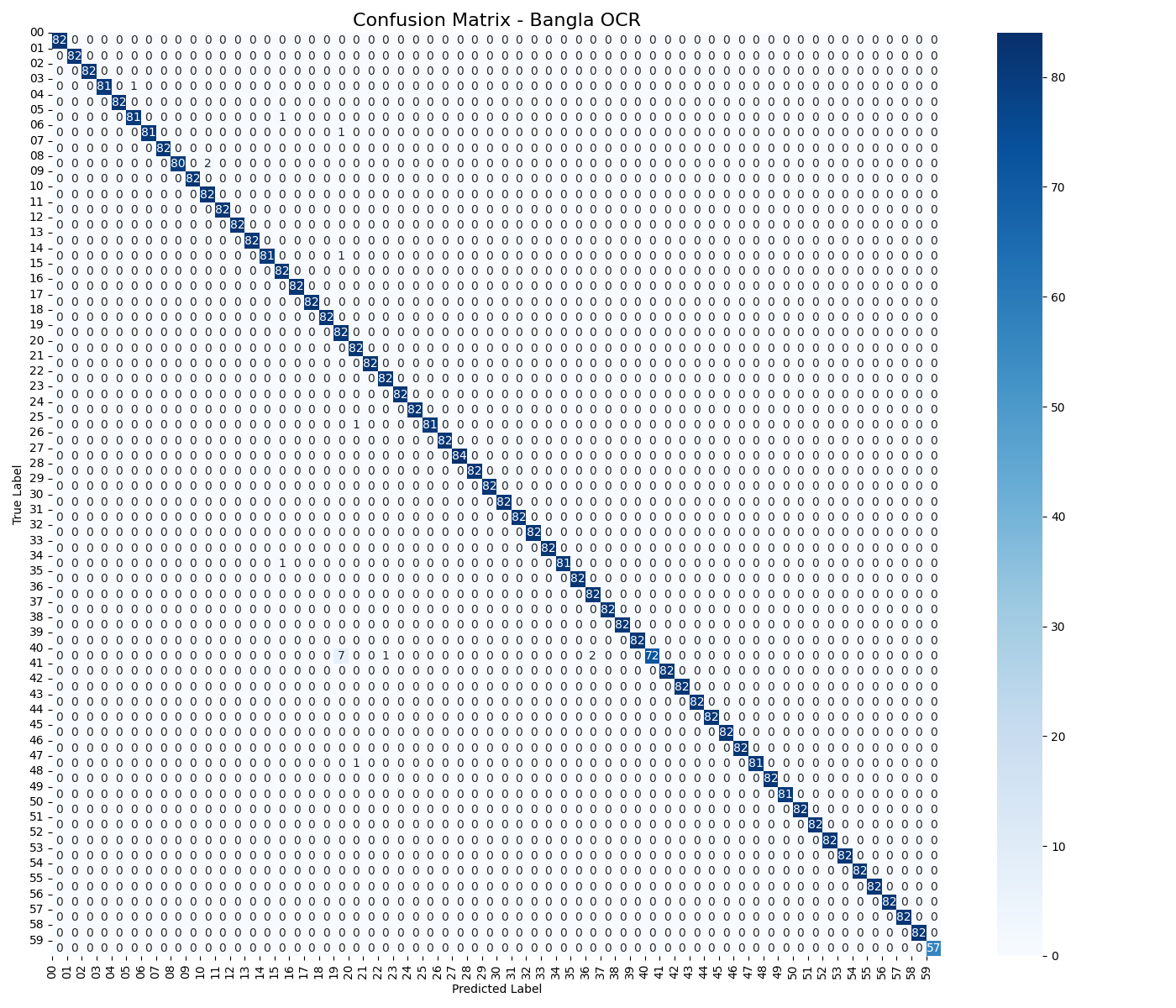}
\caption{Confusion matrix of MSFN on the BPS test set.}
\label{fig:bpsconf}
\end{figure}

\begin{figure}[!htbp]
\centering\includegraphics[width=.92\columnwidth]{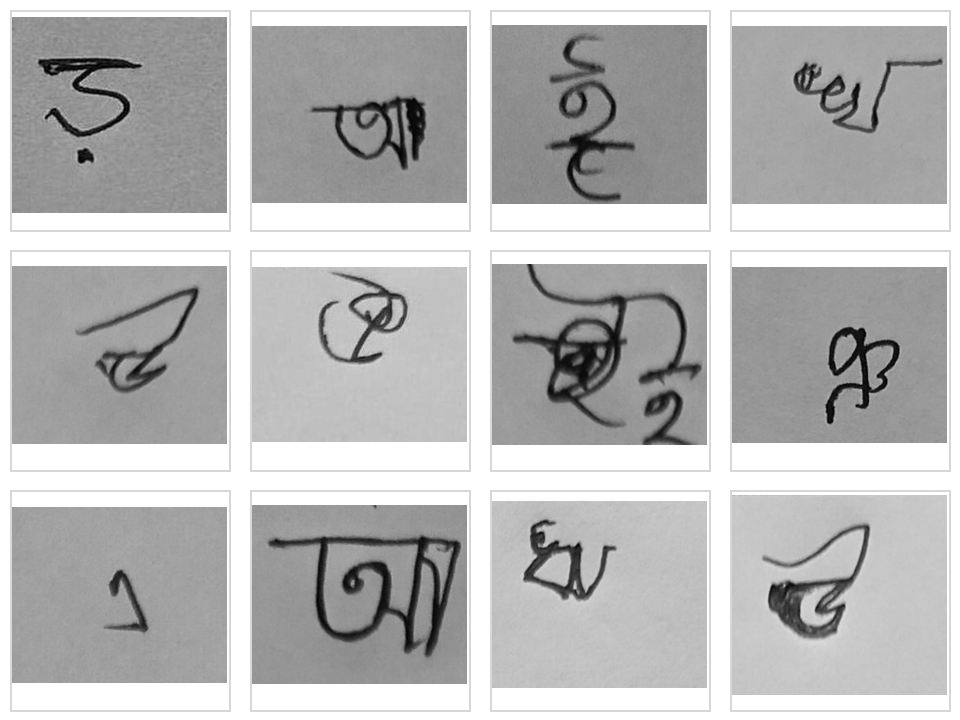}
\caption{Representative challenging handwritten characters from the BPS dataset.}
\label{fig:challenging}
\end{figure}

MSFN reaches an accuracy of 99.61\%, which is 5.35 percentage points higher than the best visual comparator in Table~\ref{tab:baselinetest}. Precision, recall and F1 are 0.9963, 0.9961, and 0.9961. The learning curves of the MSFN are shown in Fig.~\ref{fig:bpsplots}. The corresponding test confusion matrix is given in Fig.~\ref{fig:bpsconf}. To isolate the contributions of the two semantic-input strategies, head-specific experiments are needed, as stated in the limitations. Figure~\ref{fig:challenging} shows typical cropped images of primary school samples, which have incomplete strokes and different forms.

\subsection{Evaluation on additional Bangla OCR datasets}
We also evaluate results on four OCR datasets with different symbol vocabularies (D1--D4); dataset links, number of classes and split sizes are given in Table~\ref{tab:ocrdata}. Table~\ref{tab:ocrsummary} shows the split-level classification metrics as proportions, where $n$ is the sample support. Table~\ref{tab:ocrextras} shows MCC, Cohen's kappa and log loss; dashes indicate that these measurements are not available. Each report uses class indices that are local to its dataset. Hence, an index such as 41 should not be treated as the same Bangla character across datasets without its corresponding label mapping.

\begin{table*}[!t]
\centering\footnotesize
\caption{Public Bangla OCR datasets and experimental data partitions.}
\label{tab:ocrdata}
\begin{tabularx}{\textwidth}{lXrrrr}
\toprule
ID & Dataset source (Kaggle link) & Classes & Train $n$ & Val. $n$ & Test $n$\\\midrule
D1 & \href{https://www.kaggle.com/datasets/monirahammod/bangla-ocr}{\textcolor{blue}{\underline{Bangla OCR}}} & 60 & 15,584 & 1,948 & 1,949\\
D2 & \href{https://www.kaggle.com/datasets/mdtanvirahmmedrasel/bangla-alphabet-dataset}{\textcolor{blue}{\underline{Bangla Alphabet Dataset}}} & 46 & 12,180 & 1,523 & 1,523\\
D3 & \href{https://www.kaggle.com/datasets/mostafiz53/basicfinal}{\textcolor{blue}{\underline{BasicFinal}}} & 50 & 9,600 & 1,200 & 1,200\\
D4 & \href{https://www.kaggle.com/datasets/shuvokumarbasak4004/bengali-character-recognition-dataset-bcr}{\textcolor{blue}{\underline{Bengali Character Recognition (BCR)}}} & 49 & 39,239 & 4,905 & 4,905\\\bottomrule
\end{tabularx}
\end{table*}

\begin{table*}[!t]
\centering\footnotesize\setlength{\tabcolsep}{5pt}
\caption{Classification performance on the training, validation, and test sets of D1--D4.}
\label{tab:ocrsummary}
\begin{tabular}{llrrrrrr}
\toprule
Data & Split & $n$ & Accuracy & Macro precision & Macro recall & Macro F1 & Weighted F1\\\midrule
D1 & Train & 15,584 & 0.9733 & 0.9819 & 0.9733 & 0.9678 & 0.9678\\
 & Validation & 1,948 & 0.9636 & 0.9561 & 0.9637 & 0.9579 & 0.9578\\
 & Test & 1,949 & 0.9492 & 0.9426 & 0.9490 & 0.9436 & 0.9438\\\midrule
D2 & Train & 12,180 & 0.9759 & 0.9651 & 0.9760 & 0.9687 & 0.9687\\
 & Validation & 1,523 & 0.9757 & 0.9646 & 0.9756 & 0.9683 & 0.9682\\
 & Test & 1,523 & 0.9744 & 0.9641 & 0.9743 & 0.9672 & 0.9673\\\midrule
D3 & Train & 9,600 & 0.9960 & 0.9961 & 0.9960 & 0.9960 & 0.9960\\
 & Validation & 1,200 & 0.9858 & 0.9861 & 0.9858 & 0.9857 & 0.9857\\
 & Test & 1,200 & 0.9825 & 0.9834 & 0.9825 & 0.9825 & 0.9825\\\midrule
D4 & Train & 39,239 & 1.0000 & 1.0000 & 1.0000 & 1.0000 & 1.0000\\
 & Validation & 4,905 & 1.0000 & 1.0000 & 1.0000 & 1.0000 & 1.0000\\
 & Test & 4,905 & 1.0000 & 1.0000 & 1.0000 & 1.0000 & 1.0000\\\bottomrule
\end{tabular}
\end{table*}

\begin{table*}[!t]
\centering\footnotesize\setlength{\tabcolsep}{7pt}
\caption{Agreement metrics and log loss for D1--D4.}
\label{tab:ocrextras}
\begin{tabular}{llrrr@{\qquad}llrrr}
\toprule
Data & Split & MCC & Kappa & Log loss & Data & Split & MCC & Kappa & Log loss\\\midrule
D1 & Train & 0.9731 & 0.9729 & 3.1292 & D3 & Train & 0.9960 & 0.9960 & 2.9439\\
D1 & Val. & 0.9632 & 0.9629 & 3.1371 & D3 & Val. & 0.9856 & 0.9855 & 2.9493\\
D1 & Test & 0.9486 & 0.9483 & 3.1443 & D3 & Test & 0.9822 & 0.9821 & 2.9543\\
D2 & Train & --- & --- & --- & D4 & Train & 1.0000 & 1.0000 & 2.9318\\
D2 & Val. & --- & --- & --- & D4 & Val. & 1.0000 & 1.0000 & 2.9318\\
D2 & Test & 0.9743 & 0.9738 & 2.8756 & D4 & Test & 1.0000 & 1.0000 & 2.9318\\\bottomrule
\end{tabular}
\end{table*}

\subsection{D1: Bangla OCR dataset}
\begin{figure}[!htbp]
\centering\includegraphics[width=.99\columnwidth]{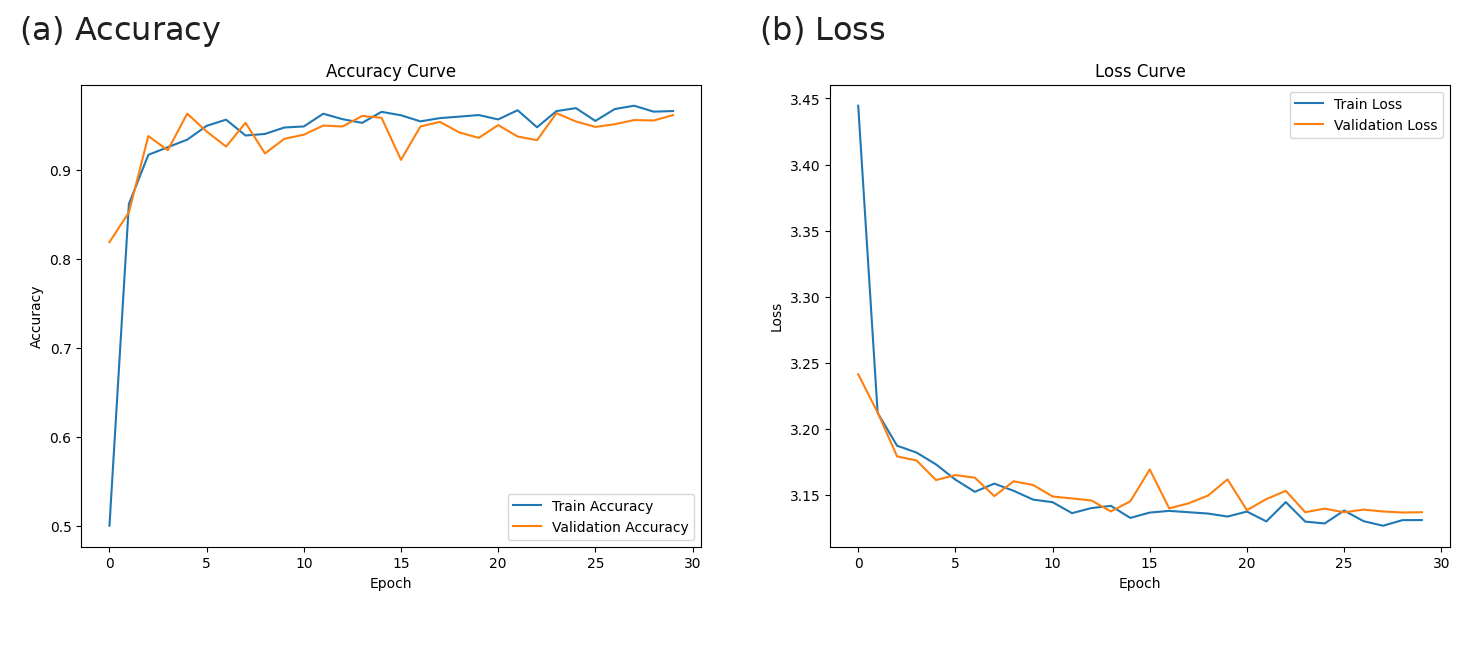}
\caption{Training and validation accuracy and loss curves for D1.}
\label{fig:d1curve}
\end{figure}

\begin{figure}[!htbp]
\centering\includegraphics[width=.85\columnwidth]{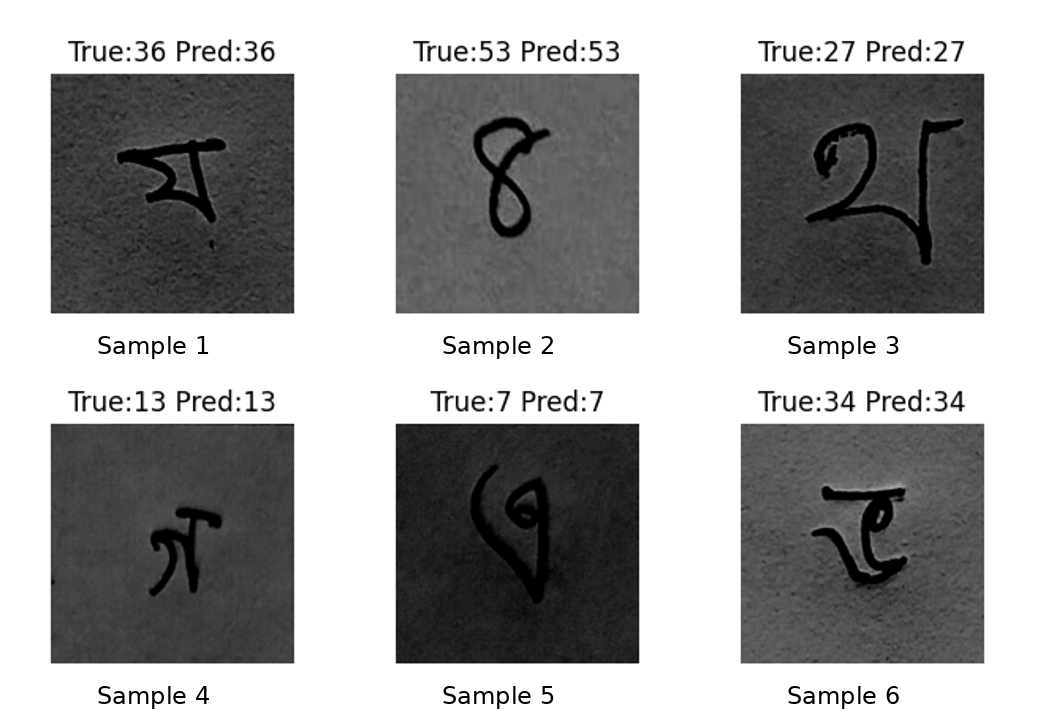}
\caption{Representative correct character predictions on D1.}
\label{fig:d1examples}
\end{figure}

D1 consists of 15,584 train, 1,948 validation and 1,949 test samples. Overall test accuracy is 94.92\% and macro F1 is 0.9436. The class-level report reveals that the mean conceals a concentrated failure: class 0 has zero test precision, recall, and F1 on 32 test images, while class 1 has recall 1.0000 and precision 0.5077. The training and validation reports show a similar discrepancy for these two indices. Among other relatively weak test classes, class 31 has F1 0.8493 and class 5 has F1 0.8525. The reported multiclass AUC is 0.9969. Figure~\ref{fig:d1curve} depicts the training and validation accuracy and loss over 30 epochs. Sample predictions from this evaluation are shown in Fig.~\ref{fig:d1examples}.

\subsection{D2: Bangla alphabet dataset}
\begin{figure*}[!t]
\centering
\begin{minipage}{.48\textwidth}\centering
\includegraphics[width=\linewidth]{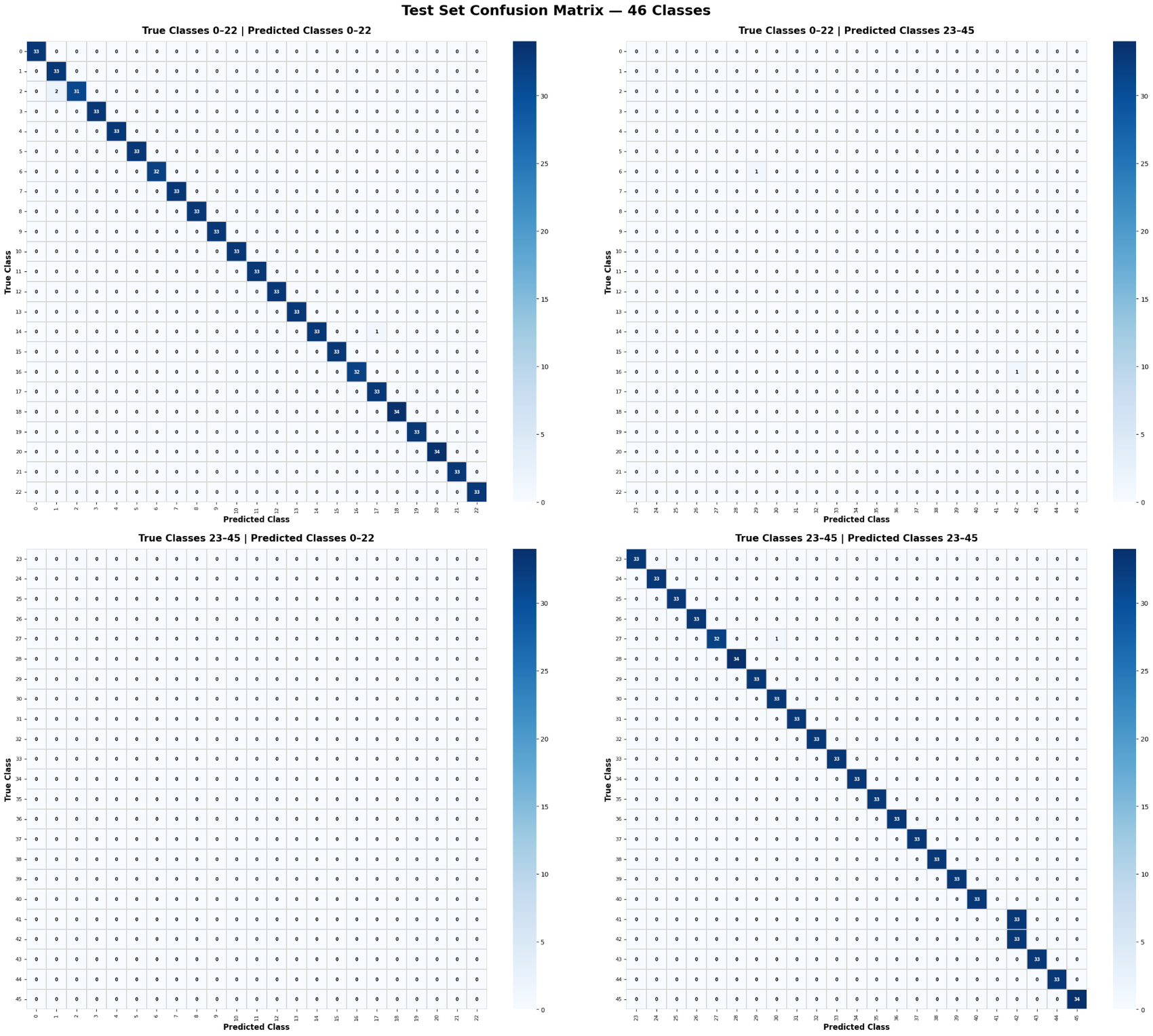}
\end{minipage}\hfill
\begin{minipage}{.48\textwidth}\centering
\includegraphics[width=.68\linewidth]{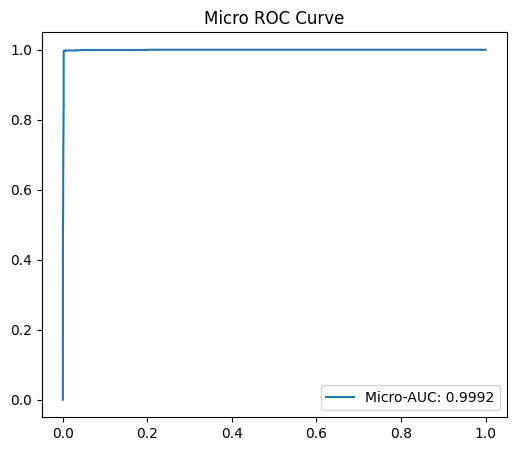}\\[-2pt]
\includegraphics[width=.49\linewidth]{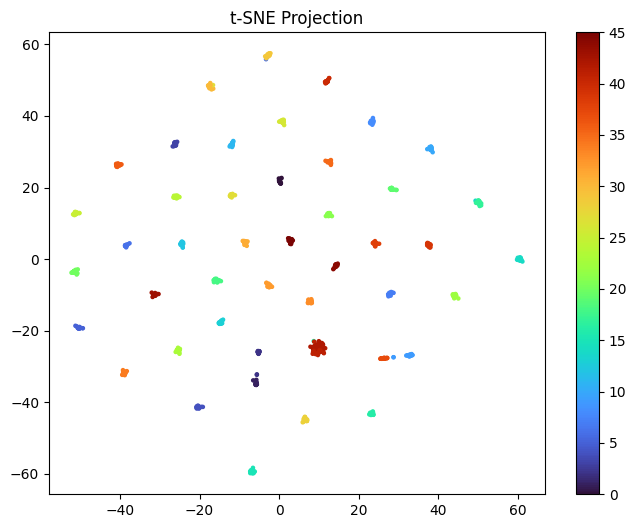}\hfill
\includegraphics[width=.49\linewidth]{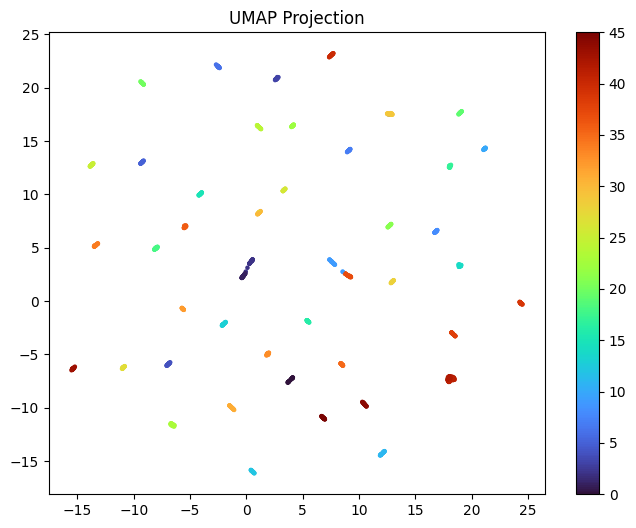}
\end{minipage}
\caption{Classification diagnostics for D2: confusion matrix (left), micro-average ROC curve (upper right), and t-SNE and UMAP projections (lower right).}
\label{fig:d2diagnostics}
\end{figure*}

D2 achieves test accuracy of 97.44\%, macro F1 of 0.9672, MCC of 0.9743 and Cohen's kappa of 0.9738. The split-level metrics are quite stable from training to testing. However, class 41 has zero recall on all 33 test examples, while the neighboring numeric index 42 has precision 0.4925 and recall 1.0000. This trend is also evident in the other split reports. The diagnostic figures contain a 46-class test confusion matrix with partitioning and a micro-average ROC curve annotated with AUC 0.9992. We also present two-dimensional t-SNE and UMAP projections in the report (Fig.~\ref{fig:d2diagnostics}). These are exploratory visualizations, not independent estimates of classification accuracy.

\subsection{D3: BasicFinal dataset}
\begin{figure}[!htbp]
\centering\includegraphics[width=.99\columnwidth]{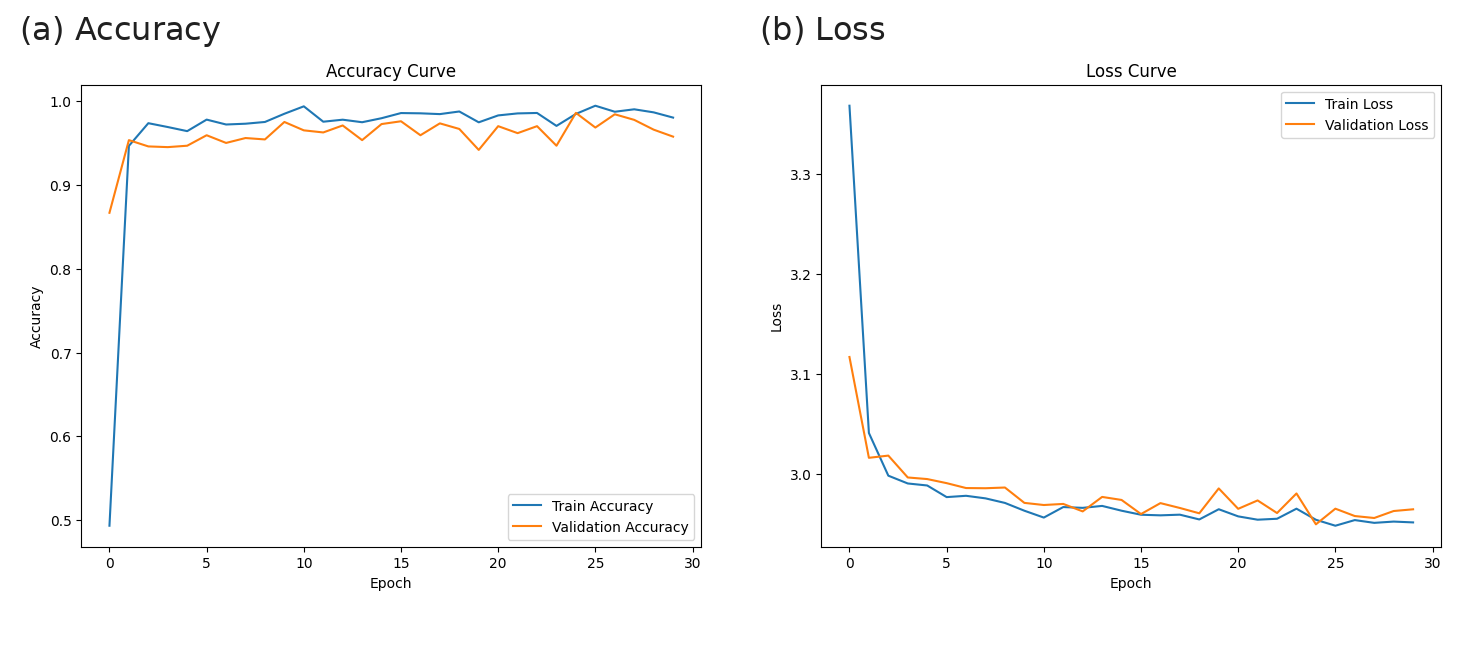}
\caption{Training and validation accuracy and loss curves for D3.}
\label{fig:d3curve}
\end{figure}

D3 consists of 50 classes, with 1,200 validation and 1,200 test images (i.e. 24 test images per class). Accuracy decreases from 99.60\% in training to 98.58\% in validation and 98.25\% in testing. The test macro F1 is 0.9825, the MCC 0.9822 and the kappa 0.9821. The smallest test F1 values are at classes 30 and 36 (0.9200 each). Class 25 records recall 0.8750, which corresponds to three missed instances out of 24. Figure~\ref{fig:d3curve} shows the training and validation accuracy and loss curves. The test log loss is 2.9543 (Table~\ref{tab:ocrextras}).

\subsection{D4: Bengali Character Recognition dataset}
\begin{figure}[!htbp]
\centering\includegraphics[width=.99\columnwidth]{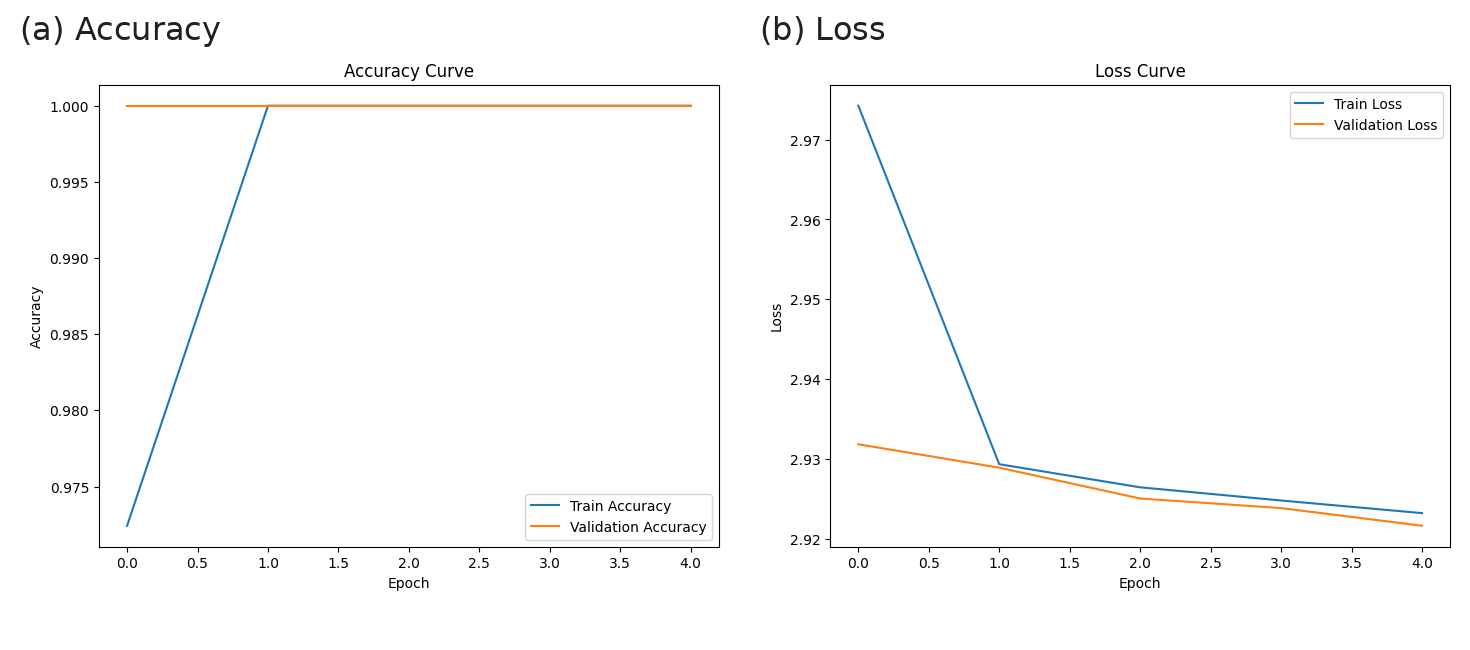}
\caption{Training and validation accuracy and loss curves for D4.}
\label{fig:d4curve}
\end{figure}

D4 contains 49 classes, with 39,239 training, 4,905 validation and 4,905 test samples. Accuracy, macro precision, macro recall, F1, MCC and kappa are equal to 1.0000 on each of the three partitions. The learning plots span five epochs as shown and display very quick improvement in accuracy (Fig.~\ref{fig:d4curve}). The log loss on the train/validation/test splits is 2.9318 for each partition. Because D4 has a different inventory and split structure, the numerical result should be seen as the result of this particular 49-class task and not as a direct comparison with 60-class BPS recognition.

\subsection{Class-wise error analysis}
Table~\ref{tab:classissues} pulls out representative hard classes from the full per-class tables. The examples were chosen because they exhibit weak recall or F1 values although the scores are strong across the dataset. Class identifiers are extracted directly from experiment logs. Full class-wise precision, recall, F1 and support for all three splits of D1--D4 are reported in the supplementary table accompanying this paper.

\begin{table}[!htbp]
\centering\footnotesize\setlength{\tabcolsep}{4pt}
\caption{Class-wise performance of challenging test classes in D1--D3.}
\label{tab:classissues}
\begin{tabular}{lrrrrr}\toprule
Data & ID & $n$ & Precision & Recall & F1\\\midrule
D1 & 0 & 32 & 0.0000 & 0.0000 & 0.0000\\
D1 & 1 & 33 & 0.5077 & 1.0000 & 0.6735\\
D1 & 31 & 32 & 0.7561 & 0.9688 & 0.8493\\
D1 & 5 & 32 & 0.8966 & 0.8125 & 0.8525\\
D2 & 41 & 33 & 0.0000 & 0.0000 & 0.0000\\
D2 & 42 & 33 & 0.4925 & 1.0000 & 0.6600\\
D3 & 30 & 24 & 0.8846 & 0.9583 & 0.9200\\
D3 & 36 & 24 & 0.8846 & 0.9583 & 0.9200\\
D3 & 25 & 24 & 1.0000 & 0.8750 & 0.9333\\\bottomrule
\end{tabular}
\end{table}

\section{Discussion}
\subsection{Comparative performance on the BPS dataset}
The BPS experiments all cover the same 60-class recognition problem, but there is a lot of variation across the nine visual classifiers. The custom DCNN achieved a 94.26\% test accuracy, followed by CNN--BiGRU (90.83\%) and MobileNetV2 (90.14\%). The modified ResNet152V2 achieved 77.06\% and the vision transformer obtained 48.83\%. These differences are informative for practical model selection: a larger backbone did not necessarily outperform a compact task-specific CNN on our primary-school images. Training time and the size of the serialized model also varied widely, so the configuration with the highest accuracy is not necessarily the best solution for a low-cost classroom device.

The result for the vision transformer deserves special attention. Convolutional models have local connectivity and translation equivariance built in, whereas a patch-based transformer has to learn useful spatial relationships using attention \cite{dosovitskiy2020image}. Thus, a data set that has many irregular strokes but relatively few independent examples per class may benefit from the convolutional inductive bias. This is a plausible account for the observed gap, not a controlled test of inductive bias per se: initialization, augmentation, learning rate, and architecture size may also be at play. The result does not conflict with findings from transformer-based Bangla studies conducted with different datasets and tuning conditions \cite{tapu2025bangla}.

The MSFN experiment reached an accuracy of 99.61\% on BPS, compared to 94.26\% for the strongest visual baseline, a difference of 5.35 percentage points. The motivation for our semantic branch is that a class description provides an additional target for representation when an image contains an ambiguous or incomplete stroke. In prototype scoring, the image feature is compared with all the projected class representations. Another integration mechanism is concatenation at the feature level. Since these designs use different classification inputs, we must perform separate ablations for the individual contributions before we can attribute the accuracy gain to a specific fusion operation. We thus interpret the MSFN score as a consequence of the evaluated configuration, and not as evidence that linguistic representations alone solved every difficult character.

\subsection{Performance across additional OCR datasets}
Four additional evaluations of OCR broaden the empirical picture, but they do not make up a single common benchmark. The overall test accuracy was 94.92\% on D1, but class 0 had no correctly recognized test examples while class 1 obtained complete recall with substantially lower precision. D2 obtained an accuracy of 97.44\% but also failed for class 41. The results show that there is still a need for macro measures and per-class confusion, even when the overall accuracy looks good. D3 reached 98.25\% test accuracy and showed less concentrated class-level error in the supplied reports. D4 achieved 100\% test accuracy on its 49 labels. This applies to the specific reported split and is not evidence of errorless performance on previously unseen writers or another dataset.

The OCR learning curves, confusion matrices, and two-dimensional embedding plots provide complementary views. Learning trajectories indicate when the optimization converged. Confusion matrices show systematic pairwise errors. t-SNE and UMAP projections provide qualitative views on how the learned feature space separates labels. None of these graphics replace evaluation on an independent test distribution. The relatively high log-loss numbers that occur alongside several high-accuracy runs also make probability calibration an interesting investigation alongside accuracy and F1.

\subsection{Limitations and future directions}
Some aspects of the evaluation restrict the conclusions. First, the BPS experiments were conducted on a fixed set of isolated characters. The generalization to new schools and writers should be evaluated on a writer-disjoint split (when writer identities are available) and on independent datasets such as CMATERdb \cite{sarkar2012cmaterdb1}. Second, a matched ablation is needed to disentangle the effects of visual backbone, mBERT-derived prototypes, projection layer and fusion strategy. In particular, prototype scoring and class-conditioned concatenation have to be evaluated using an explicitly defined inference interface, such that no ground-truth class information is available at prediction time. Third, the four additional OCR datasets differ in terms of class coverage and split sizes, and thus directly pooling their accuracies would be misleading. Finally, our experiments focus on recognition rather than downstream transcription or classroom assessment where segmentation errors and processing cost become important.

In future work we plan to validate our model in a writer-independent setting, explicitly compare the performance of the fusion heads to a shared visual-only backbone, analyze common character confusions, and calibrate the predicted probabilities. The most powerful configurations could then be made more practical on low-resource hardware through model compression via pruning, quantization or distillation. These steps are based on observed model behavior, and they provide a more useful basis for deployment decisions than a single headline accuracy number.

\section{Conclusion}
We have investigated isolated Bangla character and digit recognition on primary-school handwriting using nine visual baselines and a multimodal visual--semantic framework. The highest visual-only BPS test accuracy was 94.26\%, obtained with the custom DCNN. The MSFN evaluation reached 99.61\%. The difference motivates further examination of class-aware semantic representations, while controlled ablations and independent-writer tests remain necessary to establish their contribution and generalization. Four more OCR datasets yielded test accuracies of 94.92\%, 97.44\%, 98.25\% and 100.00\% on different class inventories. Their class-wise reports illustrate why strong aggregate scores should be complemented with confusion analysis and explicit dataset descriptions. Overall, the experiments show that robust recognition of Bangla handwriting depends on both the representation learned by a model and the diversity and evaluation design of the handwriting used to test it.

\section*{Data availability}
The BPS study design and model results are described in the main text. Identifiers for public OCR datasets are listed in Table~\ref{tab:ocrdata}. Class-wise reports for the other four datasets and their split-level summary statistics can be found in the supplementary files \path{All_OCR_Classwise_Results.csv} and \path{OCR_Split_Summary.csv}.

\begingroup\footnotesize\setlength{\bibsep}{1pt}\bibliography{references}\endgroup
\end{document}